\documentclass[letterpaper]{article} 
\usepackage[preprint]{aaai2027}  
\usepackage[hyphens]{url}  
\usepackage{graphicx} 
\usepackage{natbib}  
\usepackage{caption} 
\usepackage{algorithm}
\usepackage{algpseudocode}

\usepackage{newfloat}
\usepackage{listings}
\DeclareCaptionStyle{ruled}{labelfont=normalfont,labelsep=colon,strut=off} 
\floatstyle{ruled}
\newfloat{listing}{tb}{lst}{}
\floatname{listing}{Listing}

\usepackage{booktabs}

\usepackage{amsmath,amsfonts,amsthm}
\usepackage{multirow}
\usepackage{enumitem}

\newtheorem{theorem}{Theorem}
\newtheorem{proposition}[theorem]{Proposition}

\newtheorem{assumption}[theorem]{Assumption}

\newcommand{\our}{\texttt{\textsc{BoL}}}

\usepackage[most]{tcolorbox}

\newtcbox{\qbox}{
    on line,
    boxrule=0.3pt,
    arc=1mm,
    boxsep=0.6pt,
    left=2pt,
    right=2pt,
    top=0pt,
    bottom=0pt,
    colback=white,
    colframe=black
}
\title{Traveling Light: A Bayesian Optimization Layer for Parallel Experimental Design}

\author {
    Shengbo Wang\textsuperscript{\rm 1},
    Ke Li\textsuperscript{\rm 2, 3, 4, 5}\corresponding
}
\affiliations {
    \textsuperscript{\rm 1}School of Computer Science and Engineering, University of Electronic Science and Technology of China, Chengdu, China\\
    \textsuperscript{\rm 2}Earlham Institute, Norwich Research Park, Colney Lane, Norwich, NR4 7UZ, United Kingdom\\
    \textsuperscript{\rm 3}School of Computing Sciences, University of East Anglia, Norwich, NR4 7TJ, United Kingdom\\
    \textsuperscript{\rm 4}Living Systems Institute, University of Exeter, Stocker Rd, Exeter, EX4 40D, United Kingdom\\
    \textsuperscript{\rm 5}Department of Computer Science, University of Exeter, Rennes Dr, Exeter, EX4 4RN,United Kingdom\\
    shnbo.wang@foxmail.com, Ke.Li@earlham.ac.uk
}

\begin{document}

\maketitle

\begin{abstract}
Parallel experimental design (PED) is becoming increasingly challenging as modern scientific applications combine expressive feature representations, massive candidate pools, and high-throughput experimentation. Batch Bayesian optimization (BO) methods improve decision quality through increasingly sophisticated acquisition strategies, but their computational and algorithmic complexity limits scalability to modern PED. In this work, we revisit batch BO from a weight-space perspective and propose the Bayesian Optimization Layer (\our), a lightweight weight-space decision layer for scalable PED. The weight-space formulation enables an analytical characterization of the discrepancy introduced by deferred feedback: we show that this discrepancy accumulates with batch depth while remaining modulated by posterior uncertainty. Building on this insight, we derive a batch-depth-aware decision distribution via covariance inflation, enabling progressively stronger exploration while leaving posterior inference unchanged. This yields a fully decomposable batch construction strategy in which decisions are generated independently without hallucinated observations or intermediate posterior updates. Experiments on synthetic optimization benchmarks, molecular design, and perturbation screening demonstrate that \our\ achieves competitive optimization performance while reducing computational cost by up to three orders of magnitude, making it well-suitable for modern PED.
\end{abstract}






\section{Introduction}

Parallel experimental design (PED) is entering a new scalability regime in modern scientific discovery. In applications such as genome-scale perturbation screening \cite{BockDC22} and molecular discovery \cite{GmezBombarelli2016DesignOE}, candidates are increasingly described by high-dimensional representations, candidate pools can contain thousands to millions of possibilities, and high-throughput laboratory platforms can evaluate hundreds of candidates in a single round \cite{HuangLHKRR24}. This combination makes batch decision making increasingly difficult: as representations, candidate pools, and experimental throughput continue to scale, the ability to prioritize informative experiments risks becoming the limiting factor in PED.

Bayesian optimization (BO) has become a powerful framework for PED \cite{garnett2023}. At its core, BO couples a surrogate model to represent the objective, with an acquisition rule to select experiments. Over the past decade, batch BO methods have substantially improved batch quality, theoretical understanding, and support for constrained, structured, and multi-fidelity problems \cite{WangGKJ18,ErikssonP21,MossLGR21}. However, these gains come at the cost of increasingly elaborate decision procedures. Methods that explicitly optimize batch utility can incur computational costs that grow rapidly with the batch size, limiting their applicability to relatively small batches \cite{GonzalezDHL16,WangCLF20,NavaM022}. Methods designed to reduce the cost of large-batch decision making alleviate this burden, but they often rely on continuous optimization assumptions \cite{ErikssonPGTP19}, struggle to extend to high-dimensional representation spaces \cite{AdachiHJHOO24}, or exhibit exploration behavior that is difficult to calibrate in practice \cite{KandasamyKSP18}. Consequently, despite substantial progress, existing batch BO methods remain difficult to deploy at the scale required by PED.

Given these difficulties, we revisit one design choice in the BO pipeline: the surrogate model. Current BO methods predominantly rely on kernel-based surrogates, whose strong expressiveness and flexibility come at the expense of increasingly expensive posterior inference, acquisition evaluation, and batch construction.
Encouragingly, recent developments demonstrate the growing potential of weight-space models for scalable BO. Projected linear Bayesian models have demonstrated competitive performance against state-of-the-art kernel methods in high-dimensional optimization \cite{DoumontFMGMP26}; random-feature approximations recast kernel methods in the weight space, substantially reducing the cost of posterior sampling while preserving much of their statistical behavior when exact kernels become prohibitive \cite{WilsonBTMD20}. These observations suggest that weight-space models offer a promising foundation for sequential BO, leaving open how they can be leveraged to improve the scalability of batch decision making.

Building on this perspective, we extend the weight-space paradigm from surrogate modeling to batch decision making. In particular, we investigate how unavailable feedback should influence sequential decisions within a batch. The weight-space formulation reveals that its effect accumulates systematically with batch depth, leading to a principled batch decision strategy. Based on this insight, we develop the Bayesian Optimization Layer (\our), a weight-space batch BO framework that naturally supports growing candidate pools and experimental throughput for modern PED.

Our main contributions are summarized as follows:

\begin{enumerate}
    \item We extend the weight-space paradigm from surrogate modeling to batch decision making, establishing a new perspective in which posterior inference and decision generation are treated as separate components. The formulation naturally supports scalable batch decision making over both continuous and discrete search spaces.

    \item We provide a principled analysis of deferred feedback in weight space, showing that its influence accumulates systematically with batch depth. This leads to a covariance inflation mechanism that accounts for unavailable feedback while preserving fully decomposable batch construction.

    \item We evaluate \our\ on computer-simulated chemical and real-world biological optimization benchmarks, demonstrating competitive optimization performance together with substantially improved computational scalability over existing batch BO methods.
\end{enumerate}

\section{Preliminaries}

\subsection{Problem Formulation}
We consider PED as an expensive black-box optimization problem over a candidate space $\mathcal{X}$. The objective is to optimize an unknown function $f:\mathcal{X}\rightarrow\mathbb{R}$, where $f(\mathbf{x})$ denotes the experimental outcome associated with a candidate $\mathbf{x}\in\mathcal{X}$. Depending on the application, $\mathcal{X}$ may be either continuous or discrete, with $\mathbf{x}$ representing a feasible experimental configuration (e.g., molecules or perturbations).

Experimental evaluations are assumed to be expensive and noisy. At optimization round $t$, let $\mathcal{D}_t=\{(\mathbf{x}_i,y_i)\}_{i=1}^{N_t}$ denote the set of observations collected so far, $y_i=f(\mathbf{x}_i)+\epsilon_i$, 
$\epsilon_i\sim\mathcal{N}(0,\sigma^2)$, and $\sigma^2$ is the observation noise variance. At each round, a batch of $q$ candidates, $\mathcal{B}_t=\{\mathbf{x}_t^{(1)},\ldots,\mathbf{x}_t^{(q)}\}$, is selected for parallel evaluation. The resulting observations are incorporated into the dataset, $\mathcal{D}_{t+1}
= \mathcal{D}_t \cup \left\{ (\mathbf{x},y) \mid \mathbf{x}\in\mathcal{B}_t \right\}$, and the optimization proceeds iteratively until the experimental budget is exhausted.


\subsection{Batch Bayesian Optimization}

BO addresses expensive black-box optimization by maintaining a probabilistic surrogate model of the unknown objective and iteratively selecting informative evaluations.

Gaussian processes (GPs) are the most widely adopted surrogate models \cite{RasmussenW06}. A GP places a prior over the objective function, i.e., $f(\mathbf{x}) \sim \mathcal{GP} \!\left( m(\mathbf{x}), k(\mathbf{x},\mathbf{x}') \right)$,
where $m(\cdot)$ is the prior mean and $k(\cdot,\cdot)$ is a positive-definite covariance kernel. Given the observations $\mathcal D_t$, let $X=(\mathbf{x}_1,\ldots,\mathbf{x}_{N_t})^\top$, $ \mathbf y=(y_1,\ldots,y_{N_t})^\top$,
and denote by $K=k(X,X)$ and $\mathbf{k}_*=k(X,\mathbf{x})$.
The predictive mean and variance at a candidate $\mathbf{x}$ are given by
\begin{equation}
\begin{aligned}
    \mu_t(\mathbf{x}) &= m(\mathbf{x}) + \mathbf{k}_*^\top \left( K+\sigma^2I \right)^{-1} \bigl(\mathbf y-m(X)\bigr),
    \\
    \sigma_t^2(\mathbf{x}) &= k(\mathbf{x},\mathbf{x}) - \mathbf{k}_*^\top \left( K+\sigma^2I  \right)^{-1} \mathbf{k}_*.
\end{aligned}
\label{eq:gpr}
\end{equation}
Common kernels such as the squared exponential and Matérn kernels induce highly expressive priors over functions, enabling GPs to model a broad class of objective functions.

BO selects new evaluations by maximizing an acquisition function constructed from the GP posterior. The acquisition function quantifies the utility of evaluating a candidate by balancing exploitation of regions with high predicted objective values against exploration of regions with high predictive uncertainty. In batch BO, the objective is to construct a set of $q$ candidates simultaneously,
\begin{equation}
    \mathcal B_t
    =
    \arg\max_{\mathcal B\subset\mathcal X,\ |\mathcal B|=q}
    \mathcal U(\mathcal B\mid\mathcal D_t),
\end{equation}
where $\mathcal U(\cdot)$ is a batch utility function defined over the entire candidate set rather than individual points. Representative utility functions include batch expected improvement and information gains \cite{WangCLF20,MossLGR21}. 

Jointly optimizing the batch utility becomes computationally challenging as the batch size increases. To address this, Thompson Sampling (TS) has emerged as an attractive alternative for large-batch BO. TS draws a sample function from the GP posterior and selects its maximizer as the next evaluation. Repeating this procedure independently produces a batch of candidates \cite{KandasamyKSP18}. However, independently sampled functions often lead to redundant evaluations within a batch. Recent studies have introduced diversity mechanisms to improve batch quality while preserving computational efficiency \cite{NavaM022}.


\subsection{Weight-space Bayesian Surrogate}

While GPs are typically introduced from a function-space perspective, Bayesian inference can equivalently be formulated in weight space whenever a finite-dimensional feature representation is available. Let $\phi:\mathcal{X}\rightarrow\mathbb{R}^{D}$ denote a feature mapping for each experimental configuration. The unknown objective is represented as a Bayesian linear model,
\begin{equation}
    f(\mathbf{x}) = \phi(\mathbf{x})^{\top}\mathbf{w}, \quad \mathbf{w} \sim \mathcal{N}(\mathbf{0},\Sigma_0),
\end{equation}
where $\mathbf{w}\in\mathbb{R}^{D}$ denotes the latent weight vector and $\Sigma_0$ is the prior covariance over weights. This formulation naturally induces the covariance function
$k(\mathbf{x},\mathbf{x}') = \phi(\mathbf{x})^{\top} \Sigma_0 \phi(\mathbf{x}')$.
More generally, kernel methods can be interpreted as operating in a (possibly infinite-dimensional) feature space through the corresponding feature mapping, whereas weight-space models perform Bayesian inference directly over the coefficients of the feature representation \cite{WilsonBTMD20}.

Conditioning on the observations $\mathcal{D}_t$ yields the Gaussian posterior $p_t(\mathbf w) = \mathcal N \left( \boldsymbol{\mu}_t, \Sigma_t \right)$, where
\begin{equation}
    \Sigma_t = \left( \Sigma_0^{-1} + \frac{1}{\sigma^2} \Phi_t^\top\Phi_t \right)^{-1}, \quad \boldsymbol{\mu}_t = \frac{1}{\sigma^2} \Sigma_t \Phi_t^\top \mathbf y,
    \label{eq:weight-posterior}
\end{equation}
with $\Phi_t = \left[ \phi(\mathbf{x}_1), \ldots, \phi(\mathbf{x}_{N_t}) \right]^\top$. Unlike kernel-based posterior sampling, weight-space models sample directly from the posterior distribution over $\mathbf{w}$. A sampled weight vector $\mathbf{w}^{(s)} \sim p_t(\mathbf w)$ uniquely defines a complete objective function $f^{(s)}(\mathbf{x}) = \phi(\mathbf{x})^\top {\mathbf{w}^{(s)}} $, which can be evaluated at arbitrary candidate locations without explicitly constructing a joint posterior over the candidate set.


\begin{figure*}[t]
    \centering
    \includegraphics[width=\linewidth]{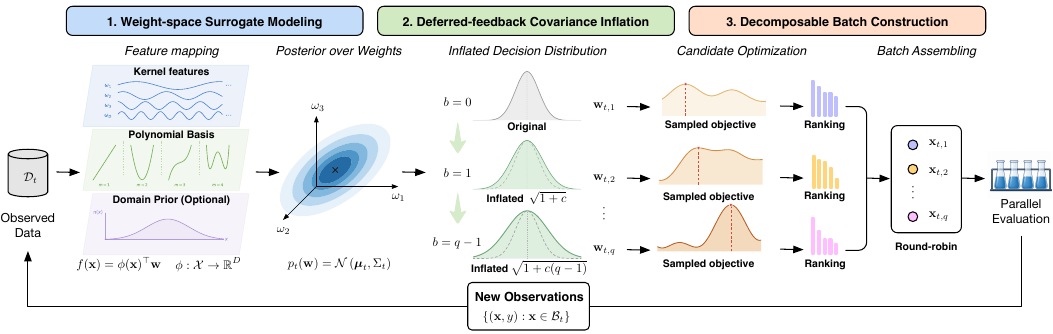}
    \caption{Overview of \our. A weight-space surrogate supports posterior inference, deferred-feedback covariance inflation enables batch-depth-aware posterior sampling, and a decomposable decision strategy constructs parallel experimental batches.}
    \label{fig:bol_overview}
\end{figure*}

\section{Method}

We introduce \our, a weight-space decision layer for PED. As illustrated in Figure~\ref{fig:bol_overview}, \our~ consists of three stages. First, a weight-space surrogate is constructed for efficient posterior inference. Second, deferred-feedback uncertainty is characterized, yielding a batch-depth-aware covariance inflation rule for decision making. Finally, a decomposable sampling strategy constructs experimental batches for parallel evaluation. Newly acquired observations are then incorporated to update the surrogate for the next optimization round.

\subsection{Weight-space Surrogate Modeling}

\our~ instantiates the weight-space surrogate using two feature families that provide complementary inductive biases. 
The first family employs a projected polynomial mapping,
\begin{equation}
    \phi_{\mathrm{poly}}(\mathbf{x})
    =
    \Psi_m\!\left(P(\mathbf{x})\right),
    \label{eq:poly_feature}
\end{equation}
where $\Psi_m(\cdot)$ denotes the polynomial feature expansion up to order $m$, and
$P(\cdot)$ is the inverse stereographic projection
\begin{equation}
P(\mathbf{x})
=
\frac{1}{\|\mathbf{x}\|^2+1}
\left(
2\mathbf{x},
\|\mathbf{x}\|^2-1
\right)^\top .
\label{eq:stereo}
\end{equation}
Following \cite{DoumontFMGMP26}, candidate representations are first mapped onto the unit hypersphere before polynomial expansion. This transformation mitigates the boundary-seeking behavior of linear models and induces a spherical inner-product geometry which closely matches the cosine similarity commonly adopted by modern embedding representations \cite{ZhangLLZ25QwenEmbedding}. The polynomial expansion then provides a compact mechanism for controlling the surrogate capacity through the maximum order $m$.

The second family is random Fourier features (RFF). Let $\phi_{\boldsymbol{\omega},b}(\mathbf{x}) = \cos(\boldsymbol{\omega}^{\top}\mathbf{x}+b)$. The RFF mapping is defined as
\begin{equation}
\phi_{\mathrm{RFF}}(\mathbf{x})
=
\sqrt{\frac{2}{D}}
\left[
\phi_{\boldsymbol{\omega}_1,b_1}(\mathbf{x}),
\ldots,
\phi_{\boldsymbol{\omega}_D,b_D}(\mathbf{x})
\right]^{\top},
\label{eq:rff_feature}
\end{equation}
where $\{\boldsymbol{\omega}_i\}_{i=1}^{D}$ are sampled from the spectral density of a stationary covariance function, and $b_i\sim\mathcal U(0,2\pi)$ are independent random phase shifts. The RFF mapping provides a weight-space approximation to stationary kernels, enabling the weight-space surrogate to retain the flexibility of kernel methods while supporting efficient posterior inference and sampling~\cite{RahimiR07}.

\subsubsection{Encoding Domain Knowledge}
Domain knowledge in experimental design may be available either as prior beliefs over model parameters or as prior preferences for candidate configurations \cite{AdachiPHOOAMC24,LiWL26a}. The former is naturally incorporated through the Bayesian weight prior $\mathbf w\sim\mathcal N(\mathbf0,\Sigma_0)$, whereas the latter can be represented by a prior score $\pi(\mathbf x)$ over candidate space. Following~\citet{QuLLDL26}, we introduce a learnable scale and offset,
\begin{equation}
    f_{\text{prior}}(\mathbf x) = A\,\pi(\mathbf x) + B = \phi_{\pi}(\mathbf x)^\top  \mathbf w_{A,B} ,
    \label{eq:prior_weight}
\end{equation}
where $A$ and $B$ calibrate the influence of the prior score, $\mathbf w_{A,B} = [A,B]^\top$ and $\phi_{\pi} (\mathbf x)= [\pi(\mathbf x), 1]^\top$. 

Together, these feature parameterizations and prior formulations provide a unified weight-space surrogate that accommodates diverse feature mappings and domain knowledge while remaining agnostic to the downstream BO strategy.

\subsection{Deferred-feedback Covariance Inflation}
\label{subsec:deferred_feedback}

\our~ is built upon posterior-based decision making. Under PED, deferred feedback changes how decision uncertainty evolves across a batch. This section analytically characterizes the uncertainty introduced by deferred feedback and shows how it can be incorporated directly into the decision layer.

At the beginning of optimization round \(t\), the weight-space surrogate provides the round-start posterior \( p_t(\mathbf w) \), which induces the predictive mean and latent posterior variance
\begin{equation}
m_t(\mathbf x)
=
\phi(\mathbf x)^\top\boldsymbol\mu_t,
\qquad
s_t^2(\mathbf x)
=
\phi(\mathbf x)^\top
\Sigma_t
\phi(\mathbf x).
\label{eq:round_start_prediction}
\end{equation}

\subsubsection{Quantifying Deferred-feedback Uncertainty}

In sequential BO, each newly acquired observation is incorporated before the next decision is made.
In PED, however, an entire batch $\mathcal B_t=\{\mathbf x_{t,1},\ldots,\mathbf x_{t,q}\}$ must be committed before any feedback becomes available. This discrepancy introduces additional uncertainty that accumulates with batch depth.

To characterize this uncertainty, we first distinguish different sources of error. We introduce a reference function representing the best approximation attainable within the adopted surrogate class, which is standard in the analysis of misspecified models~\cite{BogunovicK21}.

\begin{assumption}[Round-level model approximation]
\label{ass:model_misspecification}

Let \(f^\star\) denote the unknown objective function.
At the beginning of round \(t\), there exists a reference function
\(
\bar f_t(\mathbf x)
=
\phi(\mathbf x)^\top\mathbf w_t^\dagger,
\)
for some \(\mathbf w_t^\dagger\in\mathbb R^D\), that represents the best approximation to \(f^\star\) attainable by the adopted surrogate model.
Furthermore,
\begin{equation}
f^\star(\mathbf x)
=
\bar f_t(\mathbf x)
+
r_t(\mathbf x),
\quad
|r_t(\mathbf x)|
\le
\varepsilon_t,
\label{eq:round_model_error}
\end{equation}
where
\(\varepsilon_t\ge0\)
is the round-level model approximation error.
\end{assumption}

The introduction of \(\bar f_t\) naturally separates the prediction error into two complementary components:
\begin{equation}
f^\star(\mathbf x)-m_t(\mathbf x)
=
\underbrace{
f^\star(\mathbf x)-\bar f_t(\mathbf x)
}_{\text{model approximation}}
+
\underbrace{
\bar f_t(\mathbf x)-m_t(\mathbf x)
}_{\text{statistical estimation}}.
\label{eq:prediction_error_decomposition}
\end{equation}
The first term represents the model approximation error of the adopted surrogate, while the second term captures the statistical estimation error due to finite noisy observations. Since the latter is already represented by the posterior covariance, we focus on how the model approximation error propagates through Bayesian updating under deferred feedback. 

To quantify this propagation, we consider a counterfactual scenario in which the first \(b\) batch evaluations become available before selecting the \((b+1)\)-th element.
Let $\Phi_{t,b}
=
\left[
\phi(\mathbf x_{t,1}),
\ldots,
\phi(\mathbf x_{t,b})
\right]^\top$ and $
\mathbf r_{t,b}
=
\left[
r_t(\mathbf x_{t,1}),
\ldots,
r_t(\mathbf x_{t,b})
\right]^\top$.
We construct two paired counterfactual observation vectors
\begin{equation}
\bar{\mathbf y}_{t,b}
=
\Phi_{t,b}\mathbf w_t^\dagger
+
\boldsymbol\xi_{t,b},
~~
\mathbf y_{t,b}^{\star}
=
\Phi_{t,b}\mathbf w_t^\dagger
+
\mathbf r_{t,b}
+
\boldsymbol\xi_{t,b},
\label{eq:counterfactual_observations}
\end{equation}
where
\(
\boldsymbol\xi_{t,b}
\sim
\mathcal N(\mathbf0,\sigma^2I_b)
\).
Treating the round-start posterior
\(
\mathcal N(\boldsymbol\mu_t,\Sigma_t)
\)
as the prior, conditioning on the two observation vectors produces the paired counterfactual posterior means
\begin{equation}
\begin{aligned}
\bar{\boldsymbol\mu}_t^{(b)}
&=
\Sigma_t^{(b)}
\left(
\Sigma_t^{-1}\boldsymbol\mu_t
+
\sigma^{-2}
\Phi_{t,b}^\top
\bar{\mathbf y}_{t,b}
\right),
\\
\boldsymbol\mu_t^{\star,(b)}
&=
\Sigma_t^{(b)}
\left(
\Sigma_t^{-1}\boldsymbol\mu_t
+
\sigma^{-2}
\Phi_{t,b}^\top
\mathbf y_{t,b}^{\star}
\right),
\end{aligned}
\end{equation}
where the shared counterfactual covariance is
\begin{equation}
\Sigma_t^{(b)}
=
\left(
\Sigma_t^{-1}
+
\sigma^{-2}
\Phi_{t,b}^\top\Phi_{t,b}
\right)^{-1}.
\end{equation}

The following proposition characterizes the sensitivity 
of counterfactual posterior means to model approximation 
error as a function of batch depth under deferred feedback.
\begin{proposition}[Batch-depth posterior mean discrepancy]
\label{prop:counterfactual_mean}

Under Assumption~\ref{ass:model_misspecification}, for every
\(b=0,\ldots,q-1\)
and
\(\mathbf x\in\mathcal X\),
\begin{equation}
\left|
\phi(\mathbf x)^\top
\left(
\boldsymbol\mu_t^{\star,(b)}
-
\bar{\boldsymbol\mu}_t^{(b)}
\right)
\right|
\le
\frac{\varepsilon_t\sqrt b}{\sigma}
\,s_t(\mathbf x).
\label{eq:mean_discrepancy}
\end{equation}

\end{proposition}

Proposition~\ref{prop:counterfactual_mean} shows that the posterior discrepancy induced by model approximation error is bounded by a quantity that scales with $\sqrt{b}$ and is modulated by $s_t(\mathbf{x})$. Consequently, the posterior mean may become progressively less reliable as more decisions are made before feedback is received. Squaring Eq.~\eqref{eq:mean_discrepancy} suggests an 
additional uncertainty allowance proportional to 
$b\varepsilon_t^2 s_t^2(\mathbf{x})/\sigma^2$, 
providing a quantitative motivation for depth-dependent 
covariance inflation.

\subsubsection{Decision Distribution Inflation}

Motivated by the uncertainty decomposition in Eq.\eqref{eq:prediction_error_decomposition}, \our~accounts for the additional uncertainty arising from model approximation by enlarging the posterior decision distribution while preserving the posterior geometry encoded by $\Sigma_t$. Rather than explicitly estimating the unknown approximation error, its effect is absorbed into the decision distribution through a scalar covariance inflation. Specifically, the following batch-depth-dependent covariance inflation rule is adopted
\begin{equation}
{
\tau_{t,b}^2
=
1+c_tb,
}
\quad
b=0,\ldots,q-1,
\label{eq:batch_depth_temperature}
\end{equation}
where $c_t = {\varepsilon_t^2} / {\sigma^2}$ denotes the round-level deferred-feedback sensitivity. The resulting decision distribution for selecting the \((b+1)\)-th batch element is
\begin{equation}
\widetilde p_{t,b}(\mathbf w)
=
\mathcal N
\left(
\boldsymbol\mu_t,
\tau_{t,b}^2\Sigma_t
\right).
\label{eq:inflated_posterior}
\end{equation}
\our~therefore retains a single round-start posterior throughout batch decision making, while representing the effect of deferred feedback entirely through the decision distribution. This separation enables decomposable batch construction without intermediate posterior updates.

\subsection{Decomposable Batch Construction}

\our~instantiate batch decision making through a TS-like strategy, yielding a fully decomposable batch construction procedure for efficient parallel optimization. Each batch element is generated independently based on the same round-start posterior and the batch depth.

Specifically, for the $(b+1)$-th batch position, \our~samples a weight hypothesis from the depth-dependent decision distribution $\widetilde{\mathbf w}_{t,b} \sim \mathcal N \left( \boldsymbol\mu_t, \tau_{t,b}^2\Sigma_t \right)$. Equivalently, the sampled weight admits the reparameterized form
\begin{equation}
    \widetilde{\mathbf w}_{t,b}
    =
    \boldsymbol\mu_t
    +
    \tau_{t,b}
    \Sigma_t^{1/2}
    \mathbf z_{t,b},
    \quad
    \mathbf z_{t,b}\sim\mathcal N(\mathbf 0,\mathbf I).
    \label{eq:depth_weight_sample}
\end{equation}
The sampled weight induces the objective realization $\widetilde f_{t,b}(\mathbf x) = \phi(\mathbf x)^\top \widetilde{\mathbf w}_{t,b}$. The corresponding batch element is therefore selected as
\begin{equation}
\begin{aligned}
    \mathbf x_{t,b}
    &\in
    \arg\max_{\mathbf x\in\mathcal X}
    \widetilde f_{t,b}(\mathbf x) \\
    &=
    \arg\max_{\mathbf x\in\mathcal X}
    \left[
        \phi(\mathbf x)^\top\boldsymbol\mu_t
        +
        \tau_{t,b}
        \phi(\mathbf x)^\top
        \Sigma_t^{1/2}
        \mathbf z_{t,b}
    \right].
\end{aligned}
\label{eq:batch_depth_candidate}
\end{equation}
Since the theoretically motivated sensitivity $c_t$ depends on the unknown model-approximation error, we instantiate it in practice using a single hyperparameter $c$, such that $\tau_{t,b}^2=1+cb$. Larger values of $c$  increase the relative contribution of posterior perturbations, thereby reducing reliance on the round-start posterior mean, whereas $c=0$ recovers the nominal TS decision distribution for every batch element. Importantly, the first batch element always satisfies $\tau_{t,0}=1$ and therefore follows the nominal posterior, while subsequent elements become progressively more exploratory.

Each sampled objective is optimized independently, producing an ordered list of candidate recommendations. The final batch is assembled by merging these ranked lists while removing duplicates. Algorithm~\ref{alg:bol} summarizes the complete BOL procedure, including batch-depth covariance inflation, independent decision sampling, and batch assembly.

\begin{algorithm}[t]
\caption{\our\ for PED}
\label{alg:bol}
\begin{algorithmic}[1]
\Require Initial dataset \(\mathcal D_0\), batch size \(q\), feature map \(\phi\), exploration coefficient \(c\), number of rounds \(T\)
\For{\(t=0,\ldots,T-1\)}
    \State Fit the weight-space surrogate using \(\mathcal D_t\) and obtain
    \[\Sigma_t = \left( \Sigma_0^{-1} + \frac{1}{\sigma^2} \Phi_t^\top\Phi_t \right)^{-1}, ~ \boldsymbol{\mu}_t = \frac{1}{\sigma^2} \Sigma_t \Phi_t^\top \mathbf y\]
    \For{\(b=0,\ldots,q-1\) \textbf{(in parallel)}}
        \State Set
        $\tau_{t,b}^2 = 1+cb$
        \State Sample
        $\widetilde{\mathbf w}_{t,b}
        \sim
        \mathcal N
        \left(
        \boldsymbol\mu_t,
        \tau_{t,b}^2\Sigma_t
        \right)
        $
        \State Compute
        $\mathcal R_{t,b}
        \leftarrow
        \operatorname{rank}_{\mathbf x\in\mathcal X}
        \phi(\mathbf x)^\top\widetilde{\mathbf w}_{t,b}$
    \EndFor
    \State Assemble \(\mathcal B_t\) by round-robin traversal of
    \(\{\mathcal R_{t,b}\}_{b=0}^{q-1}\)
    \State Evaluate all candidates in \(\mathcal B_t\)
    \State Update
    $\mathcal D_{t+1}
    \leftarrow
    \mathcal D_t
    \cup
    \left\{
    (\mathbf x,y)
    :
    \mathbf x\in\mathcal B_t
    \right\}$
\EndFor
\end{algorithmic}
\end{algorithm}

\begin{figure}[t]
    \centering
    \includegraphics[width=\linewidth]{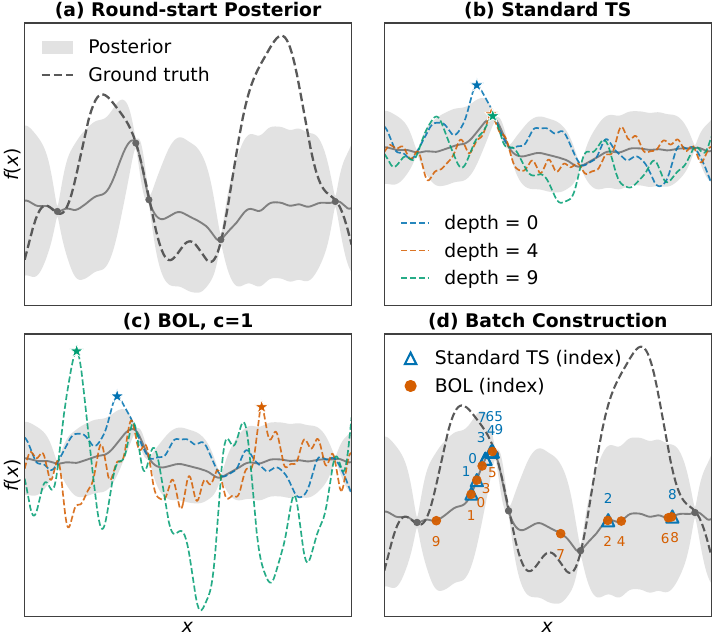}
    \caption{
    Illustration of standard TS and \our\ using a Matérn RFF surrogate ($D=512$). Both methods share the same round-start posterior and paired Gaussian innovations.
    }
    \label{fig:bol_ts_illustration}
\end{figure}

\subsubsection{Illustrative Behavior}

Figure~\ref{fig:bol_ts_illustration} illustrates the effect of decision distribution inflation under a shared round-start posterior. Standard TS and \our\ use paired Gaussian innovations, so their first decisions coincide because $\tau_{t,0}=1$. As batch depth increases, TS continues to sample from the unchanged posterior and repeatedly selects candidates near the current posterior optimum. In contrast, \our\ preserves several such high-value selections while redirecting later decisions toward alternative regions supported by substantial posterior uncertainty. This illustrates how \our\ reduces batch redundancy without imposing explicit candidate-space dispersion.

\subsubsection{Diversity}

\our~promotes decision diversity by independently sampling weight vectors from progressively enlarged decision distributions. Different sampled weights induce different objective realizations, emphasizing different directions of posterior uncertainty encoded by the posterior covariance. Consequently, later batch positions are encouraged to explore multiple plausible optima rather than repeatedly exploiting a single posterior mode.
Unlike methods that explicitly maximize candidate-space diversity, \our\ imposes no geometric constraints on the selected candidates. When explicit candidate-space diversity is desired, the proposed decision distribution can be naturally combined with existing diversity-promoting batch selection methods, such as DPP-based sampling~\cite{NavaM022}, while retaining the batch-depth-aware uncertainty representation.

\subsubsection{Computational Complexity}

Consider a discrete candidate pool containing $M$ candidates.
Posterior inference requires $\mathcal O(N_tD^2 + D^3)$.
Batch construction draws $q$ independent Gaussian samples
in $\mathbb{R}^D$, requiring $\mathcal O(qD^2)$, followed by
objective evaluation over the candidate pool with complexity
$\mathcal O(qMD)$, full ranking with $\mathcal O(qM\log M)$,
and round-robin merging with $\mathcal O(qM)$.
For $D \geq \log M$, as in our experiments, the overall
complexity reduces to
$\mathcal O\!\left(N_tD^2 + D^3 + qD^2 + qMD\right)$,
matching that of standard weight-space TS with the same
batch construction procedure.
Since the proposed covariance schedule introduces no
additional posterior inference during batch construction,
it preserves the computational efficiency of fully
decomposable posterior sampling.
For a fixed feature dimension $D$,
the computational cost scales linearly with $N_t$, $M$,
and $q$, individually.
Moreover, objective evaluation and ranking for different
weight samples can be performed in parallel,
making the method well suited to large-scale batch optimization.



\section{Experiments}
\label{sec:experiments}

We evaluate \our{} by answering the following questions:

\begin{description}[leftmargin=2.3em, labelsep=0.4em]

\item[\qbox{\textbf{Q1}}]
\textbf{Exploration calibration.}
Does the inflated decision distribution produce well-calibrated exploratory behavior under deferred feedback?

\item[\qbox{\textbf{Q2}}]
\textbf{Practical performance.}
Does \our{} achieve competitive optimization performance on real-world PED benchmarks?

\item[\qbox{\textbf{Q3}}]
\textbf{Scalability.}
Can \our{} scale to the large candidate pools, high-dimensional representations, and large batch sizes encountered in modern PED?

\end{description}


\paragraph{Common Experimental Setup} All methods share the same initial observations, candidate representations, and random seeds. After each completed batch, the surrogate is updated using all observations collected so far. Kernel-based methods refit the corresponding GP surrogate, whereas weight-space methods update the posterior distribution over model weights. All experiments are repeated over $10$ paired random seeds. Comparisons between methods use identical initial observations within each task and seed. Across tasks, the observation-noise variance is fixed to $10^{-4}$. We report mean performance across seeds together with paired uncertainty estimates for the principal comparisons.

\subsection{\qbox{\textbf{Q1}} Exploration Calibration}
\label{sec:exploration}

We first examine whether the proposed decision distribution provides a controllable exploration–exploitation trade-off under deferred feedback. This experiment is designed as a mechanism study: all configurations use the same surrogate posterior and differ only in the amount of covariance inflation applied when constructing a batch.

\paragraph{Tasks and settings.}
We consider three $2$-D synthetic objectives with distinct landscape structures: Sphere, a near-unimodal function; Branin, which contains multiple separated optima; and Ackley, a highly multimodal landscape. Their low dimensionality allows the geometric effect of covariance inflation to be measured and visualized directly. 
All methods use the same weight-space surrogates based on Matérn RFFs ($D=512$).  
We compare different strategies of \our{} using $c\in\{0,0.03,0.1,0.3,1,3\}$.
The case $c=0$ is exactly standard weight-space TS.
We use a batch size of $20$ and perform four BO rounds. All strategies use $10$ shared initial observations, giving a total budget of $90$ evaluations. 

\paragraph{Metrics.}
We evaluate two complementary metrics: optimization quality and geometric exploration.
Optimization quality is measured by the normalized improvement
\(
Q_t=(b_t-b_0)/(f^\star-b_0),
\)
where \(b_0\) is the best value among the shared initial observations and \(f^\star\) is the known global optimum. Exploration is measured by {radius coverage}, defined as the fraction of the normalized search domain covered by the accumulated BO-selected points,
excluding the shared initialization (see Appendix for the complete definition).

\begin{figure}[t]
    \centering
    \includegraphics[width=\linewidth]{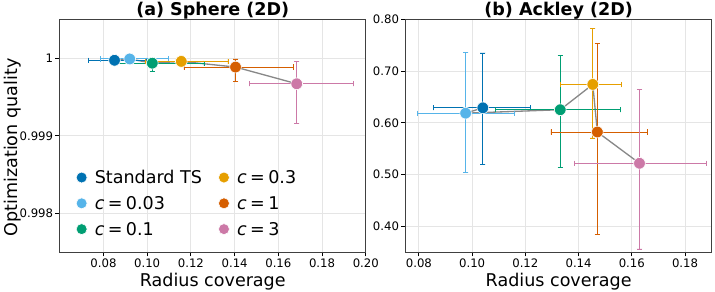}
    \caption{
    Quality–coverage trade-offs under different covariance inflation strengths. Standard TS corresponds to $c=0$. 
    }
    \label{fig:exploration_pareto}
\end{figure}

\paragraph{Results.}
Figure~\ref{fig:exploration_pareto} reports the final quality–coverage trade-off. On Sphere, TS already reaches optimal quality, while moderate covariance inflation increases coverage without a measurable loss in optimization performance. For example, the case $c=3$ increases average coverage from $0.085$ to $0.167$, while both configurations obtain quality close to $1$.
On Branin, the quality and coverage values remain similar across inflation levels, and is omitted due to space limitations. 

The clearest trade-off appears on Ackley. TS obtains average quality and coverage of $0.629$ and $0.104$, respectively, whereas \our\ with $c=0.1$ increases coverage to $0.133$ while retaining comparable quality $0.625$. Moderate inflation therefore moves the operating point toward greater exploration without materially weakening exploitation. On average, $c=0.3$ achieves a Pareto improvement over TS by improving both optimization quality and coverage. In contrast, large values such as $c=1$ and $c=3$ increasingly emphasize exploration and can reduce optimization quality, demonstrating the cost of excessive inflation.

The results support three observations. First, covariance inflation directly controls the dispersion of decisions generated under deferred feedback. Second, moderate inflation can improve geometric exploration while preserving optimization quality, particularly on multimodal landscapes. Third, excessive inflation leads to over-exploration, and increased batch dispersion should not be interpreted as a guarantee of greater cumulative domain coverage.
Therefore, the remaining experiments use the default setting $c = 1/(q-1)$, which keeps the maximum covariance inflation fixed across different batch sizes and avoids task-specific tuning. This choice is intended as a practical default rather than an optimized hyperparameter, and a more principled calibration strategy remains an interesting direction for future work.

\subsection{\qbox{\textbf{Q2}} Performance on Real-World Benchmarks}
\label{sec:performance}

\paragraph{Benchmarks.}

We evaluate \our{} on both continuous and discrete optimization tasks. Continuous optimization is evaluated on the Practical Molecular Optimization (PMO) benchmark~\cite{DuqueMBZHB24}, using the released $128$-dimensional latent representation across five PMO tasks. Discrete optimization is evaluated on five genome-wide CRISPR-based screening tasks from the GeneDisco benchmark~\cite{MehrjouSJNGBS22}, where genes are represented using $200$-dimensional Gene2Vec embeddings~\cite{Du2018Gene2vecDR}. For computational tractability, each optimization run is performed on a uniformly sampled candidate pool of $2,048$ genes shared across all compared methods. 

\paragraph{Baselines.}
We compare \our{} against representative batch BO methods from three
categories. Joint-optimization methods include \texttt{qEI}
\cite{WangCLF20}, \texttt{qUCB} \cite{BalandatKJDLWB20}, and
\texttt{GIBBON} \cite{MossLGR21}, which jointly optimize batch acquisition
functions based on expected improvement, upper confidence bounds, and
information gain, respectively. Marginal or diversity-oriented methods
include marginal Thompson sampling (\texttt{TS}) \cite{Lobato17} and \texttt{SOBER} \cite{AdachiHJHOO24}. We additionally include Random sampling (\texttt{Random}) as a reference baseline. 

To evaluate the interaction between the acquisition rule and surrogate
representation, each applicable acquisition strategy is combined with three
surrogate implementations: a GP with a Matérn kernel, an RFF approximation, and a first-order polynomial surrogate. We denote each combination using the {Acquisition-Surrogate} convention; for example, \texttt{qEI}-\texttt{GP}, \texttt{qEI}-\texttt{RFF}, and \texttt{qEI}-\texttt{Poly} denote \texttt{qEI} using the GP, RFF, and polynomial surrogates, respectively.

\paragraph{Evaluation protocol.}
Each optimization run starts from 100 randomly selected initial observations and uses a total evaluation budget of 300 function evaluations. We consider batch sizes $q\in\{10,20,30,50\}$, corresponding to $T\in\{30,15,10,6\}$ BO rounds while keeping the total evaluation budget fixed. For PMO, we evaluate both the best-so-far objective trajectory and final value. For GeneDisco, performance is measured by the top-10\% recall.

\begin{figure}[t]
    \centering
    \includegraphics[width=\linewidth]{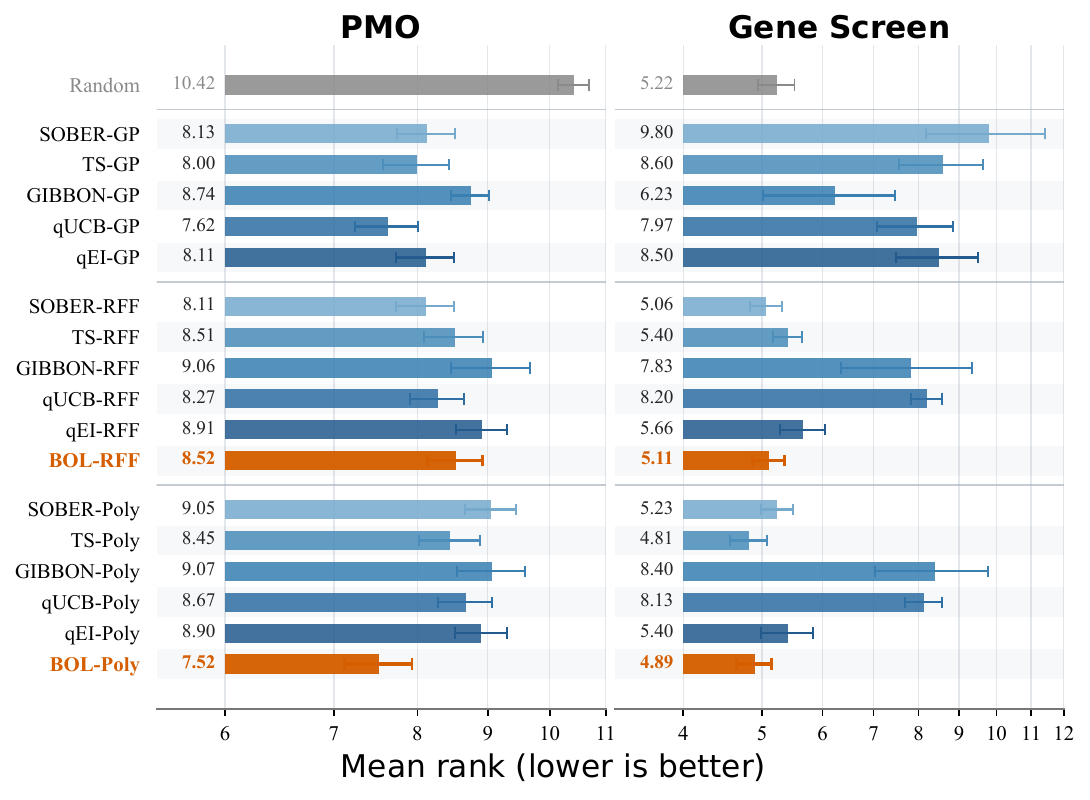}
    \caption{
    Mean within-case ranks on PMO (left) and Gene screen (right); lower is better.
    }
    \label{fig:overall_rank}
\end{figure}

\paragraph{Results.}
Figure~\ref{fig:overall_rank} shows the overall performance across both benchmark suites. 
On PMO, \our-\texttt{Poly} achieves the best overall performance, ranking first among all $18$ strategies with a mean final rank of $7.52\pm0.45$. In contrast, \our-\texttt{RFF} ranks tenth but performs comparably to the TS strategy. On GeneDisco, \our{} remains among the strongest methods for both scalable surrogate families. \our-\texttt{Poly} achieves a mean rank of $4.89\pm0.25$, comparable to \texttt{TS}-\texttt{Poly} and outperforming \texttt{SOBER}-\texttt{Poly}. Likewise, \our-\texttt{RFF} achieves $5.11\pm0.25$, matching \texttt{SOBER}-\texttt{RFF} while outperforming \texttt{TS}-\texttt{RFF}. Notably, among all evaluated methods, only \texttt{SOBER}-\texttt{RFF} and variants of \our{} achieve statistically significant improvements over \texttt{Random}, highlighting the difficulty of improving upon random exploration in real-world PED.
Overall, the conclusions are consistent across both molecular optimization and genome-wide screening. \our{} consistently belongs to the leading group without requiring task-specific tuning. Furthermore, the stronger performance of the polynomial surrogate suggests that lightweight models can provide an effective and scalable alternative to more complex kernel approximations in high-dimensional representation spaces~\cite{DoumontFMGMP26}.

\subsection{\qbox{\textbf{Q3}} Scalability Analysis}
\label{sec:scalability}

We evaluate scalability from both computational and optimization perspectives. We first summarize the acquisition time of all methods on the gene screen tasks. We then perform a substantially larger stress test using the Achilles representation (808 dimensions) together with the complete candidate pool containing $17,168$--$17,564$ genes per task \cite{MehrjouSJNGBS22}. To emulate high-throughput screening, we consider extremely large batch sizes $(q,T)\in\{(100,3),(150,2),(300,1)\}$. Based on the conclusions from Figure~\ref{fig:overall_rank}, we compare only methods that remain competitive over \texttt{Random}, namely \texttt{SOBER}-\texttt{RFF}, and \our{} variants.


\begin{table}[t]
\centering
\small
\setlength{\tabcolsep}{5pt}
\caption{Acquisition time per round (seconds) on GeneDisco.}
\label{tab:runtime}
\begin{tabular}{lr|lr}
\toprule
Method & Acquisition &
Method & Acquisition \\
\midrule
\our-\texttt{Poly}              & 6.96 &
\our-\texttt{RFF}               & {0.63} \\
\texttt{TS}-\texttt{Poly}       & 7.12 &
\texttt{TS}-\texttt{RFF}        & 0.66 \\
\texttt{SOBER}-\texttt{Poly}    & {1.31} &
\texttt{SOBER}-\texttt{RFF}     & 30.87 \\
\texttt{GIBBON}-\texttt{Poly}   & 57.48 &
\texttt{GIBBON}-\texttt{RFF}    & 277.9 \\
\texttt{qEI}-\texttt{Poly}      & 121.6 &
\texttt{qEI}-\texttt{RFF}       & 1050.8 \\
\texttt{qUCB}-\texttt{Poly}     & 118.3 &
\texttt{qUCB}-\texttt{RFF}      & 1065.8 \\
\bottomrule
\end{tabular}
\end{table}

\paragraph{Computational cost.}
Table~\ref{tab:runtime} summarizes the per-round runtime on GeneDisco. Joint acquisition methods incur the highest computational cost, requiring tens to over one thousand seconds per batch. In contrast, weight-space decision making are one to three orders of magnitude faster. Within this family, \our{} introduces virtually no additional overhead compared with \texttt{TS}, requiring comparable acquisition time across both polynomial and RFF surrogates. Combined with the competitive performance observed from Figure~\ref{fig:overall_rank}, these results indicate that \our{} achieves a favorable balance between computational efficiency and optimization quality.

\begin{figure}[t]
    \centering
    \includegraphics[width=\linewidth]
    {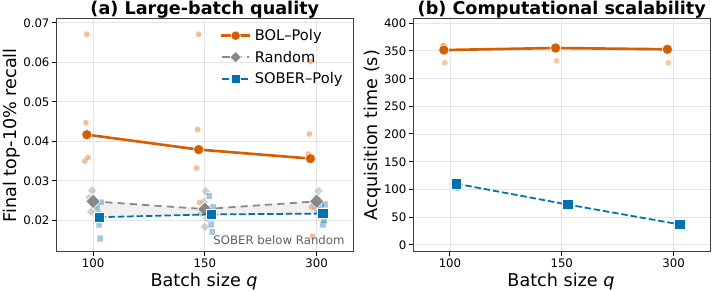}
    \caption{Quality and computational scalability on the $808$-dimensional
GeneDisco full-pool stress test.}
    \label{fig:gene-scalability}
\end{figure}

\paragraph{Large-scale stress test.}
Figure~\ref{fig:gene-scalability} evaluates scalability on $808$-dimensional
problems with over $17,000$ candidates and batch sizes up to $q=300$. Despite
$q=300$ allowing only a single optimization round, \our{} maintains higher
mean final top-$10\%$ recall than \texttt{Random} at every tested batch size, whereas \texttt{SOBER} remains below \texttt{Random} despite its lower computational cost. Under the fixed $300$-evaluation budget, the cumulative fit and acquisition time of \our{} remains nearly constant at approximately $350$ seconds across batch sizes. These results provide descriptive evidence that covariance inflation remains effective and computationally stable under severely limited sequential feedback.

\section{Conclusions}


We presented \our, a weight-space perspective on batch Bayesian optimization. By accounting for the increasing decision uncertainty induced by deferred feedback, \our\ provides a simple decomposable strategy for scalable batch construction. Experiments across synthetic optimization, molecular design, and genome-wide perturbation screening demonstrate competitive optimization performance together with substantial computational gains. We hope this work motivates future research on scalable Bayesian decision making built on increasingly expressive surrogate representations for modern AI-driven scientific discovery.


\section*{Acknowledgments} This work was supported by the UKRI Future Leaders Fellowship under grants MR/S017062/1 and MR/X011135/1; the National Natural Science Foundation of China under grants 62376056 and 62076056; Isambard AI Open Access (AIOA - 01 - 2026-06-04 - EvoRNA: Predictive Scaling of Evolution-Aware and Multimodal RNA Foundation Models for Crop Resilience); GPU compute credits provided through the Modal for Academics program; the Royal Society Faraday Discovery Fellowship (FDF/S2/251014); BBSRC Transformative Research Technologies (UKRI1875); the Royal Society International Exchanges Award (IES/R3/243136); the Kan Tong Po Fellowship (KTP/R1/231017); the Amazon Research Award; and the Alan Turing Fellowship.

\bibliography{aaai2027}

\clearpage

\appendix

\section*{Appendix}

\noindent\textbf{Contents}

\begin{itemize}
    \item Appendix A: Related Work \dotfill \pageref{app:related}
    \item Appendix B: Proofs \dotfill \pageref{app:proof}
    \item Appendix C: Theory Guided Study \dotfill \pageref{app:theory_guided_inflation}
    \item Appendix D: Experimental Details \dotfill \pageref{appendix_benchmark}
    \item Appendix E: Limitations and Impact \dotfill \pageref{appendix_limitationimpact}
\end{itemize}


\section{Related Work}
\label{app:related}

 Batch BO aims to recommend multiple candidates before receiving new observations, improving high-throughput decision making in PED. Throughout this paper, we consider the synchronous batch setting, where the entire batch is selected before any new feedback becomes available. Asynchronous batch BO, which incorporates completed evaluations during batch construction, is beyond the scope of this work and represents an interesting direction for future research \cite{KandasamyKSP18}. Existing methods can be broadly categorized into sequential batch construction, joint acquisition optimization, and diversity-aware batch selection.

\paragraph{Sequential batch construction.}
Early methods extend sequential acquisitions by constructing the batch greedily. Representative approaches include simulation matching~\cite{AzimiFF10}, Kriging Believer~\cite{Ginsbourger2010}, and GP-UCB with hallucinated observations~\cite{DesautelsKB14}, which sequentially update the surrogate using pseudo observations to encourage exploration within the batch. Local Penalization~\cite{GonzalezDHL16} instead modifies the acquisition function by introducing local exclusion regions around previously selected candidates. These methods are effective for moderate batch sizes, while batch elements remain strongly coupled through repeated surrogate or acquisition updates, therefore expensive when batch size grows.

\paragraph{Joint acquisition optimization.}
Another line of research formulates batch selection as a single optimization problem over the entire batch rather than constructing candidates greedily. Representative examples include gradient-based optimization of $q$-EI~\cite{WangCLF20}, information-theoretic methods such as GIBBON~\cite{MossLGR21}, and recent energy--entropy acquisition functions~\cite{TeufelSF24}, which explicitly optimize the collective utility of multiple evaluations. More recently, tractable reformulations have also been proposed to avoid the combinatorial complexity of batch optimization. For example, multipoint Probability of Optimality (qPO) maximizes the probability that the selected batch contains the global optimum, while deriving an additive acquisition that circumvents expensive joint optimization~\cite{FromerWMTHC25}. These methods generally achieve stronger decision-theoretic formulations than greedy construction, but often require specialized optimization procedures or approximations for efficient batch selection.

\paragraph{Batch diversification strategies.}
A complementary line of work focuses on reducing redundancy among batch evaluations through explicit or structural diversification mechanisms. Thompson sampling (TS) provides a simple randomized strategy by independently optimizing multiple functions drawn from the posterior~\cite{KandasamyKSP18,Lobato17}. Since different posterior samples may induce different maximizers, TS can construct a batch without directly optimizing a coupled acquisition function. However, the resulting diversity is entirely determined by the estimated posterior and may diminish when posterior uncertainty is underestimated.

Determinantal point processes (DPPs) provide a more explicit quality--diversity trade-off by favoring subsets whose candidates are individually promising and mutually dissimilar. DPP-based GP bandit methods use posterior covariance to distribute evaluations across distinct uncertain regions~\cite{KathuriaDK16}, while diversified TS combines posterior-sample quality with DPP-based repulsion~\cite{NavaM022}. Bayesian quadrature offers another distributional perspective. In particular, SOBER constructs representative batches by exploiting the duality between Bayesian optimization and Bayesian quadrature, enabling highly parallel selection over discrete and mixed spaces~\cite{AdachiHJHOO24}. Energy--entropy acquisition similarly introduces an explicit entropy component to control the balance between exploitation and batch-level exploration~\cite{TeufelSF24}.

Diversity can also arise structurally through decomposition of the search space. Batched high-dimensional BO based on Mondrian partitions fits local additive GPs within adaptively divided regions, allowing evaluations to be distributed across multiple subspaces~\cite{WangGKJ18}. TuRBO maintains multiple local trust regions and allocates batch evaluations across local surrogate models, thereby supporting scalable parallel search while limiting the concentration of evaluations in a single global region~\cite{ErikssonPGTP19}. Related multi-solution formulations further seek sets of optima spanning distinct high-performing regions~\cite{MausWEG23}. These methods become increasingly effective as sufficient local information accumulates to support reliable regional modeling, but their reliance on continuous local geometry makes them less directly applicable to discrete optimization problems commonly encountered in PED.

Despite their different implementations, these approaches introduce diversity through posterior samples, candidate-space repulsion, representative sampling distributions, or spatial decomposition. They generally construct the batch conditional on a fixed posterior uncertainty model. When the surrogate representation is misspecified, however, posterior covariance may not adequately reflect uncertainty in unexplored directions, causing posterior-based diversification mechanisms to remain overly concentrated. Our method instead modifies the decision distribution in weight space. By progressively inflating its covariance with batch depth while preserving the posterior geometry, it represents the additional uncertainty induced by deferred feedback and allows different batch elements to correspond to alternative model hypotheses rather than merely separated candidate locations.

\section{Proof of Proposition~\ref{prop:counterfactual_mean}}
\label{app:proof}

\begin{proof}
Fix an optimization round \(t\), a batch depth
\(b\in\{0,\ldots,q-1\}\), and a candidate
\(\mathbf x\in\mathcal X\).
For \(b\ge 1\), recall that the paired counterfactual observation vectors are
\begin{equation}
\bar{\mathbf y}_{t,b}
=
\Phi_{t,b}\mathbf w_t^\dagger
+
\boldsymbol\xi_{t,b},
\quad
\mathbf y_{t,b}^{\star}
=
\Phi_{t,b}\mathbf w_t^\dagger
+
\mathbf r_{t,b}
+
\boldsymbol\xi_{t,b}.
\label{eq:proof_paired_observations}
\end{equation}
Because the same noise realization is used in both counterfactual constructions,
\begin{equation}
\mathbf y_{t,b}^{\star}
-
\bar{\mathbf y}_{t,b}
=
\mathbf r_{t,b}.
\label{eq:proof_observation_difference}
\end{equation}

Treating the round-start posterior
\(\mathcal N(\boldsymbol\mu_t,\Sigma_t)\)
as the common prior, the two counterfactual posterior means are
\begin{align}
\bar{\boldsymbol\mu}_t^{(b)}
&=
\Sigma_t^{(b)}
\left(
\Sigma_t^{-1}\boldsymbol\mu_t
+
\sigma^{-2}
\Phi_{t,b}^{\top}
\bar{\mathbf y}_{t,b}
\right),
\label{eq:proof_reference_mean}
\\
\boldsymbol\mu_t^{\star,(b)}
&=
\Sigma_t^{(b)}
\left(
\Sigma_t^{-1}\boldsymbol\mu_t
+
\sigma^{-2}
\Phi_{t,b}^{\top}
\mathbf y_{t,b}^{\star}
\right),
\label{eq:proof_oracle_mean}
\end{align}
where
\begin{equation}
\Sigma_t^{(b)}
=
\left(
\Sigma_t^{-1}
+
\sigma^{-2}
\Phi_{t,b}^{\top}\Phi_{t,b}
\right)^{-1}.
\label{eq:proof_counterfactual_covariance}
\end{equation}
Subtracting Equation~\eqref{eq:proof_reference_mean} from
Equation~\eqref{eq:proof_oracle_mean} and using
Equation~\eqref{eq:proof_observation_difference} gives
\begin{equation}
\boldsymbol\mu_t^{\star,(b)}
-
\bar{\boldsymbol\mu}_t^{(b)}
=
\sigma^{-2}
\Sigma_t^{(b)}
\Phi_{t,b}^{\top}
\mathbf r_{t,b}.
\label{eq:proof_mean_difference}
\end{equation}

For notational convenience, write
\[
\Sigma_b=\Sigma_t^{(b)},
\quad
\Phi_b=\Phi_{t,b},
\quad
\mathbf r_b=\mathbf r_{t,b},
\quad
\boldsymbol\phi=\phi(\mathbf x).
\]
The predictive discrepancy at \(\mathbf x\) is therefore
\begin{equation}
\left|
\boldsymbol\phi^\top
\left(
\boldsymbol\mu_t^{\star,(b)}
-
\bar{\boldsymbol\mu}_t^{(b)}
\right)
\right|
=
\sigma^{-2}
\left|
\boldsymbol\phi^\top
\Sigma_b
\Phi_b^\top
\mathbf r_b
\right|.
\label{eq:proof_predictive_difference}
\end{equation}

Since \(\Sigma_b\) is positive definite, let
\(\Sigma_b^{1/2}\) denote its symmetric positive-definite square root.
Applying the Cauchy--Schwarz inequality yields
\begin{align}
&\sigma^{-2}
\left|
\boldsymbol\phi^\top
\Sigma_b
\Phi_b^\top
\mathbf r_b
\right| \nonumber \\
=&
\sigma^{-1}
\left|
\left(
\Sigma_b^{1/2}\boldsymbol\phi
\right)^\top
\left(
\sigma^{-1}
\Sigma_b^{1/2}\Phi_b^\top\mathbf r_b
\right)
\right|
\nonumber\\
\le&
\sigma^{-1}
\left\|
\Sigma_b^{1/2}\boldsymbol\phi
\right\|_2
\left\|
\sigma^{-1}
\Sigma_b^{1/2}\Phi_b^\top\mathbf r_b
\right\|_2.
\label{eq:proof_cauchy_schwarz}
\end{align}

We next bound the second factor.
From Equation~\eqref{eq:proof_counterfactual_covariance},
\begin{equation}
\Sigma_b^{-1}
=
\Sigma_t^{-1}
+
\sigma^{-2}\Phi_b^\top\Phi_b.
\label{eq:proof_precision_identity}
\end{equation}
Premultiplying and postmultiplying by \(\Sigma_b^{1/2}\) gives
\begin{equation}
I_D
=
\Sigma_b^{1/2}
\Sigma_t^{-1}
\Sigma_b^{1/2}
+
\sigma^{-2}
\Sigma_b^{1/2}
\Phi_b^\top\Phi_b
\Sigma_b^{1/2}.
\label{eq:proof_identity_decomposition}
\end{equation}
Because
\(\Sigma_b^{1/2}\Sigma_t^{-1}\Sigma_b^{1/2}\)
is positive semidefinite,
\begin{equation}
\sigma^{-2}
\Sigma_b^{1/2}
\Phi_b^\top\Phi_b
\Sigma_b^{1/2}
\preceq
I_D.
\label{eq:proof_contraction}
\end{equation}
Consequently,
\begin{equation}
\left\|
\sigma^{-1}
\Sigma_b^{1/2}\Phi_b^\top
\right\|_{\mathrm{op}}
\le
1,
\label{eq:proof_operator_bound}
\end{equation}
where \(\|\cdot\|_{\mathrm{op}}\) denotes the spectral norm. Hence,
\begin{equation}
\left\|
\sigma^{-1}
\Sigma_b^{1/2}\Phi_b^\top\mathbf r_b
\right\|_2
\le
\|\mathbf r_b\|_2.
\label{eq:proof_residual_operator_bound}
\end{equation}

Substituting Equation~\eqref{eq:proof_residual_operator_bound} into
Equation~\eqref{eq:proof_cauchy_schwarz} gives
\begin{align}
\left|
\boldsymbol\phi^\top
\left(
\boldsymbol\mu_t^{\star,(b)}
-
\bar{\boldsymbol\mu}_t^{(b)}
\right)
\right|
&\le
\sigma^{-1}
\left\|
\Sigma_b^{1/2}\boldsymbol\phi
\right\|_2
\|\mathbf r_b\|_2
\nonumber\\
&=
\sigma^{-1}
\sqrt{
\boldsymbol\phi^\top
\Sigma_b
\boldsymbol\phi
}
\,
\|\mathbf r_b\|_2
\nonumber\\
&=
\frac{\|\mathbf r_{t,b}\|_2}{\sigma}
s_t^{(b)}(\mathbf x).
\label{eq:proof_residual_bound}
\end{align}

Under Assumption~\ref{ass:model_misspecification},
$ |r_t(\mathbf x_{t,\ell})|
\le
\varepsilon_t$ for every $
\ell=1,\ldots,b
$. It follows that
\begin{equation}
\|\mathbf r_{t,b}\|_2^2
=
\sum_{\ell=1}^{b}
r_t^2(\mathbf x_{t,\ell})
\le
b\varepsilon_t^2,
\end{equation}
and therefore
\begin{equation}
\|\mathbf r_{t,b}\|_2
\le
\varepsilon_t\sqrt b.
\label{eq:proof_residual_norm}
\end{equation}
Combining Equations~\eqref{eq:proof_residual_bound} and
\eqref{eq:proof_residual_norm} establishes the first inequality:
\begin{equation}
\left|
\phi(\mathbf x)^\top
\left(
\boldsymbol\mu_t^{\star,(b)}
-
\bar{\boldsymbol\mu}_t^{(b)}
\right)
\right|
\le
\frac{\varepsilon_t\sqrt b}{\sigma}
s_t^{(b)}(\mathbf x).
\label{eq:proof_first_bound}
\end{equation}

Moreover, observe from
Equation~\eqref{eq:proof_precision_identity} that
\begin{equation}
\Sigma_b^{-1}
=
\Sigma_t^{-1}
+
\sigma^{-2}\Phi_b^\top\Phi_b
\succeq
\Sigma_t^{-1}.
\end{equation}
Since inversion reverses the Loewner order for positive-definite matrices, $\Sigma_b \preceq \Sigma_t$.
Thus, for every \(\mathbf x\in\mathcal X\),
\begin{equation*}
s_t^{(b)2}(\mathbf x)
=
\phi(\mathbf x)^\top
\Sigma_b
\phi(\mathbf x)
\le
\phi(\mathbf x)^\top
\Sigma_t
\phi(\mathbf x)
=
s_t^2(\mathbf x),
\end{equation*}
which implies
\begin{equation}
s_t^{(b)}(\mathbf x)
\le
s_t(\mathbf x).
\label{eq:proof_standard_deviation_order}
\end{equation}
Combining Equations~\eqref{eq:proof_first_bound} and
\eqref{eq:proof_standard_deviation_order} gives
\begin{equation*}
\left|
\phi(\mathbf x)^\top
\left(
\boldsymbol\mu_t^{\star,(b)}
-
\bar{\boldsymbol\mu}_t^{(b)}
\right)
\right|
\le
\frac{\varepsilon_t\sqrt b}{\sigma}
s_t^{(b)}(\mathbf x)
\le
\frac{\varepsilon_t\sqrt b}{\sigma}
s_t(\mathbf x).
\end{equation*}

For \(b=0\), no counterfactual observation is incorporated.
By definition,
\[
\boldsymbol\mu_t^{\star,(0)}
=
\bar{\boldsymbol\mu}_t^{(0)}
=
\boldsymbol\mu_t,
\quad
\Sigma_t^{(0)}
=
\Sigma_t,
\]
and both inequalities hold trivially because their right-hand sides are zero.
Finally, if \(\varepsilon_t=0\), Assumption~\ref{ass:model_misspecification}
implies
\[
r_t(\mathbf x)=0,
\quad
\forall\,\mathbf x\in\mathcal X.
\]
Hence
\(\mathbf r_{t,b}=\mathbf 0\)
for every \(b\), and Equation~\eqref{eq:proof_mean_difference} yields
\begin{equation}
\boldsymbol\mu_t^{\star,(b)}
=
\bar{\boldsymbol\mu}_t^{(b)}.
\end{equation}
This equality removes only the additional posterior correction induced by model
misspecification; the common counterfactual posterior mean may still differ from
the round-start mean \(\boldsymbol\mu_t\) through ordinary Bayesian updating.
\end{proof}

\section{Theory-Guided Covariance Inflation}
\label{app:theory_guided_inflation}

Squaring the discrepancy bound in
Proposition~\ref{prop:counterfactual_mean} motivates an
additional exploration allowance of
$b(\varepsilon^2/\sigma^2)s_t^2(x)$, yielding the
covariance inflation factor $1+c_tb$ with
$c_t=\varepsilon^2/\sigma^2$.
We investigate the effectiveness of this theory-guided
coefficient in a controlled setting where the model
approximation error $\varepsilon$ is known exactly.

\paragraph{Controlled Investigation Setup.}
We maximize $f_a(x)=-(x-0.2)^2+aT_3(x)$ over a grid of 401
equally spaced points in $[-1,1]$, where $T_3(x)=4x^3-3x$,
using a quadratic surrogate.
For $a\neq 0$, the residual $aT_3(x)$ attains alternating
extrema at $-1$, $-1/2$, $1/2$, and $1$.
By the Chebyshev equioscillation theorem, $-(x-0.2)^2$ is
therefore the best uniform quadratic approximation to
$f_a(x)$, with approximation error $\varepsilon=|a|$.
With Gaussian observation noise of known standard deviation
$\sigma=0.1$, the amplitudes $a\in\{0,0.05,0.1\}$ yield
theory-guided coefficients $c_t\in\{0,0.25,1\}$,
respectively, without additional tuning.
We compare standard TS, \our{} with the theory-guided
coefficient $c_t$ (denoted as \our{}-Theory), and \our{}
with the default coefficient $c=1/(q-1)$
(denoted as \our{}-Default).
For each of 20 paired seeds, all methods share eight initial
evaluations and the same noise realization at each candidate,
followed by four batches of size $q=10$.
We report final simple regret, defined as the gap between
the grid maximum and the best noiseless objective value
among the 48 evaluated points.

\begin{table}[t]
    \centering
    \caption{Mean final simple regret in units of $10^{-3}$
    across 20 paired seeds under different levels of
    model misspecification. Lower is better.}
    \label{tab:theory_guided_inflation}
    \small
    \setlength{\tabcolsep}{4pt}
    \begin{tabular}{@{}lrrr@{}}
        \toprule
        Method & $a=0$ & $a=0.05$ & $a=0.10$ \\
        \midrule
        TS             & 0.00125 & 0.0524 & 1.51 \\
        \our{}-Default & 0.00250 & 0.0307 & 1.28 \\
        \our{}-Theory  & 0.00125 & 0.0278 & 0.247 \\
        \bottomrule
    \end{tabular}
\end{table}

\begin{table}[t]
    \centering
    \caption{Paired mean regret differences
    (\our{}-Theory minus baseline) in units of $10^{-3}$,
    with 95\% bootstrap confidence intervals obtained
    by resampling the 20 seed pairs. Negative differences
    favour \our{}-Theory.}
    \label{tab:theory_guided_inflation_paired}
    \small
    \setlength{\tabcolsep}{4pt}
    \begin{tabular}{@{}llrc@{}}
        \toprule
        $a$ & Baseline & Mean difference & 95\% CI \\
        \midrule
        0    & TS      & $0$        & $[0,\,0]$ \\
             & Default & $-0.00125$ & $[-0.00375,\,0]$ \\
        \addlinespace
        0.05 & TS      & $-0.0246$  & $[-0.0901,\,0.0117]$ \\
             & Default & $-0.00290$ & $[-0.0411,\,0.0304]$ \\
        \addlinespace
        0.10 & TS      & $-1.26$    & $[-2.46,\,-0.323]$ \\
             & Default & $-1.03$    & $[-1.99,\,-0.259]$ \\
        \bottomrule
    \end{tabular}
\end{table}

\paragraph{Results.}
Tables~\ref{tab:theory_guided_inflation}
and~\ref{tab:theory_guided_inflation_paired} summarize
the optimization performance and paired statistical
comparisons, respectively.
At $a=0$, \our{}-Theory recovers TS exactly.
At $a=0.05$, \our{}-Theory achieves lower mean regret
than both baselines, although the paired confidence
intervals include zero.
At $a=0.1$, \our{}-Theory substantially reduces mean
regret relative to both baselines, with the corresponding
paired 95\% confidence intervals excluding zero.
Furthermore, the counterfactual posterior mean discrepancy
satisfies the theoretical bound across all 962,400
pointwise checks along the \our{}-Theory trajectories.
These results illustrate the potential of
Proposition~\ref{prop:counterfactual_mean}
to guide the magnitude of covariance inflation when
the model approximation error is known.
Estimating this error online remains an open problem.

\section{Experimental Details}
\label{appendix_benchmark}


Our implementation is based on BoTorch and GPyTorch using PyTorch~2.6. All experiments were conducted on a workstation running Ubuntu~22.04.5 LTS equipped with an Intel Core i9-12900KF CPU and a single NVIDIA GeForce RTX~3090 GPU (24\,GB memory). Al methods were evaluated under the same software and hardware environment.

\subsection{Metrics in \qbox{\textbf{Q1}}}
\label{appendix_q1_metrics}
We measure optimization quality using normalized improvement, $Q_t = \frac{b_t-b_0}{f^\star-b_0}$, where $b_0$ is the best objective value among the shared initial observations, $b_t$ is the best value observed by round $t$, and $f^\star$ is the known global optimum. We measure cumulative geometric exploration using calibrated radius coverage. The input domain is first mapped to ($[0,1]^d$). We generate $8192$ fixed Sobol anchor points and choose a dimension-specific radius $r_d$ using an independent $80$-point Sobol design. The radius is set to the median anchor-to-design nearest-neighbor distance. Coverage is defined as
\begin{equation*}
C_t
=
\frac{1}{8192}
\sum_{j=1}^{8192}
\mathbb I
\left[
\min_{\mathbf x\in\mathcal S_t}
\lVert \mathbf z_j-\mathbf x\rVert_2
\le r_d
\right],
\end{equation*}
where $\mathcal S_t$ contains only the points selected during BO and excludes the shared initialization. Together, quality and coverage characterize whether increased decision dispersion provides additional exploration without an excessive loss of optimization performance.

\subsection{Practical molecular optimization}
\label{sec:pmo}

The PMO experiment spans five chemically distinct objectives, six batch sizes, two finite weight-space surrogate models, and a broad set of established batch acquisition baselines.

\paragraph{Search space.}
Molecules are optimized in the 128-dimensional latent space of a frozen
SELFIES variational autoencoder trained on ZINC250K released by \citet{DuqueMBZHB24}. The search domain is $[-5,5]^{128}$, and latent points are decoded deterministically to SELFIES
and then canonicalized as SMILES.  Invalid decodes receive score zero. 

\paragraph{Molecular objectives.}
All objectives are maximized and return values in $[0,1]$.  The two similarity and rediscovery objectives (Albuterol and Celecoxib) measure proximity to a specified drug, whereas the three activity objectives (DRD2, GSK3$\beta$ and JNK3) are learned classifiers. Descriptions of each task are listed in Table~\ref{tab:pmo-tasks}.

\begin{table}[t]
    \centering
    \small
    \caption{The five molecular optimization objectives.  Morgan radii use
    the standard convention in which radius 2 corresponds to ECFP4 and radius
    3 to FCFP6.}
    \label{tab:pmo-tasks}
    \begin{tabular}{p{0.15\linewidth}p{0.74\linewidth}}
        \toprule
        Objective & Definition and interpretation \\
        \midrule
        Albuterol & Tanimoto similarity to albuterol using a
        radius-2 feature Morgan count fingerprint.  The similarity is divided
        by $0.75$ and clipped at one, so the objective rewards entry into the
        target's local chemical neighborhood. \\
        Celecoxib & Tanimoto similarity to celecoxib using a
        radius-2 Morgan count fingerprint.  This is a narrow rediscovery task
        whose optimum corresponds to reconstructing the target structure. \\
        DRD2 & Predicted probability of activity against the dopamine D2
        receptor, obtained from a learned PMO oracle using a $2048$-dimensional
        radius-3 feature Morgan count fingerprint. \\
        GSK3$\beta$ & Predicted probability of activity against glycogen
        synthase kinase 3 beta, obtained from a learned PMO oracle using a
        $2048$-bit ECFP4 fingerprint. \\
        JNK3 & Predicted probability of activity against c-Jun N-terminal
        kinase 3, obtained from a learned PMO oracle using a $2048$-bit ECFP4
        fingerprint. \\
        \bottomrule
    \end{tabular}
\end{table}


\paragraph{Evaluation and reproducibility.}
For each objective, batch size, seed, and strategy we record the final best-so-far oracle value and the normalized trapezoidal area under the best-so-far trajectory (AUC) on the nominal budget axis $100+T q$.  Because raw oracle values are not commensurate across tasks, the primary cross-task summary first ranks the $18$ strategies within each objective--batch-size--seed cell; ties receive their average rank.  Reported mean ranks then average these cell-wise ranks.  Pairwise comparisons use the key objective $\times$ batch size $\times$ seed $\times$ surrogate, with $10,000$ bootstrap resamples clustered by objective and seed.

All methods use hyperparameter fitting with MLL targets, a fixed noise variance of $10^{-4}$, and a normalization reference size of $512$ in BoTorch \cite{BalandatKJDLWB20}. Two weight-space surrogate models are included: an adaptive first-order spherical polynomial model with $130$ features and a Mat\'ern RFF approximation with $2,048$ features. Acquisition optimization uses $64$ raw samples, $5$ optimization restarts, and $50$ optimizer iterations; \texttt{qEI} employes log transformation as supported by BoTorch; \texttt{qUCB} uses $\beta=0.2$, while Monte Carlo use $32$ samples. For \texttt{SOBER}, we follow the default configuration with $1,024$ recommendation candidates, $128$ Nystr\"om points, and a pruning threshold of $5$ \footnote{https://github.com/ma921/SOBER}. 

\begin{figure*}
    \centering
    \includegraphics[width=0.98\textwidth]{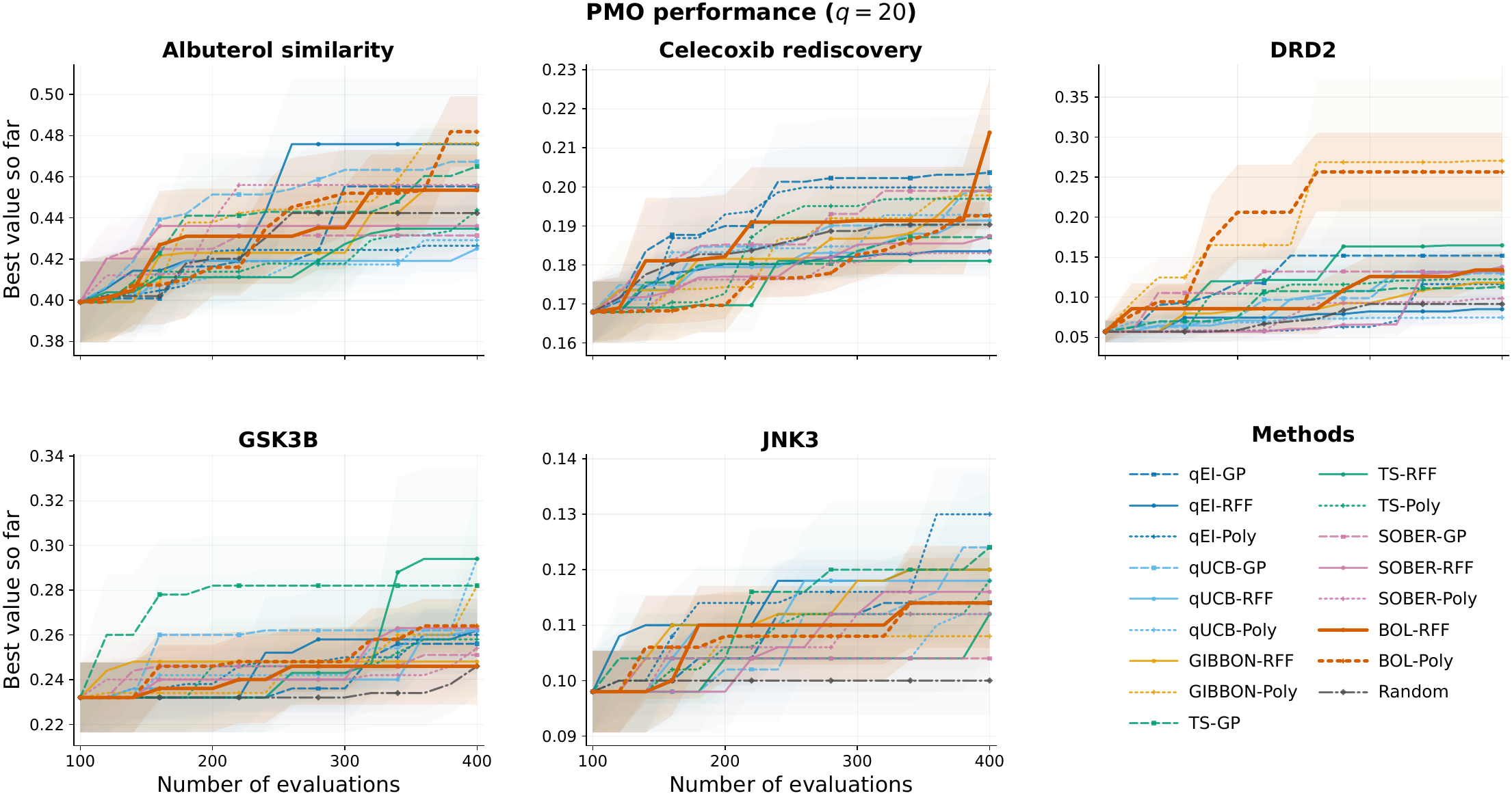}\par\medskip
    \includegraphics[width=0.98\textwidth]{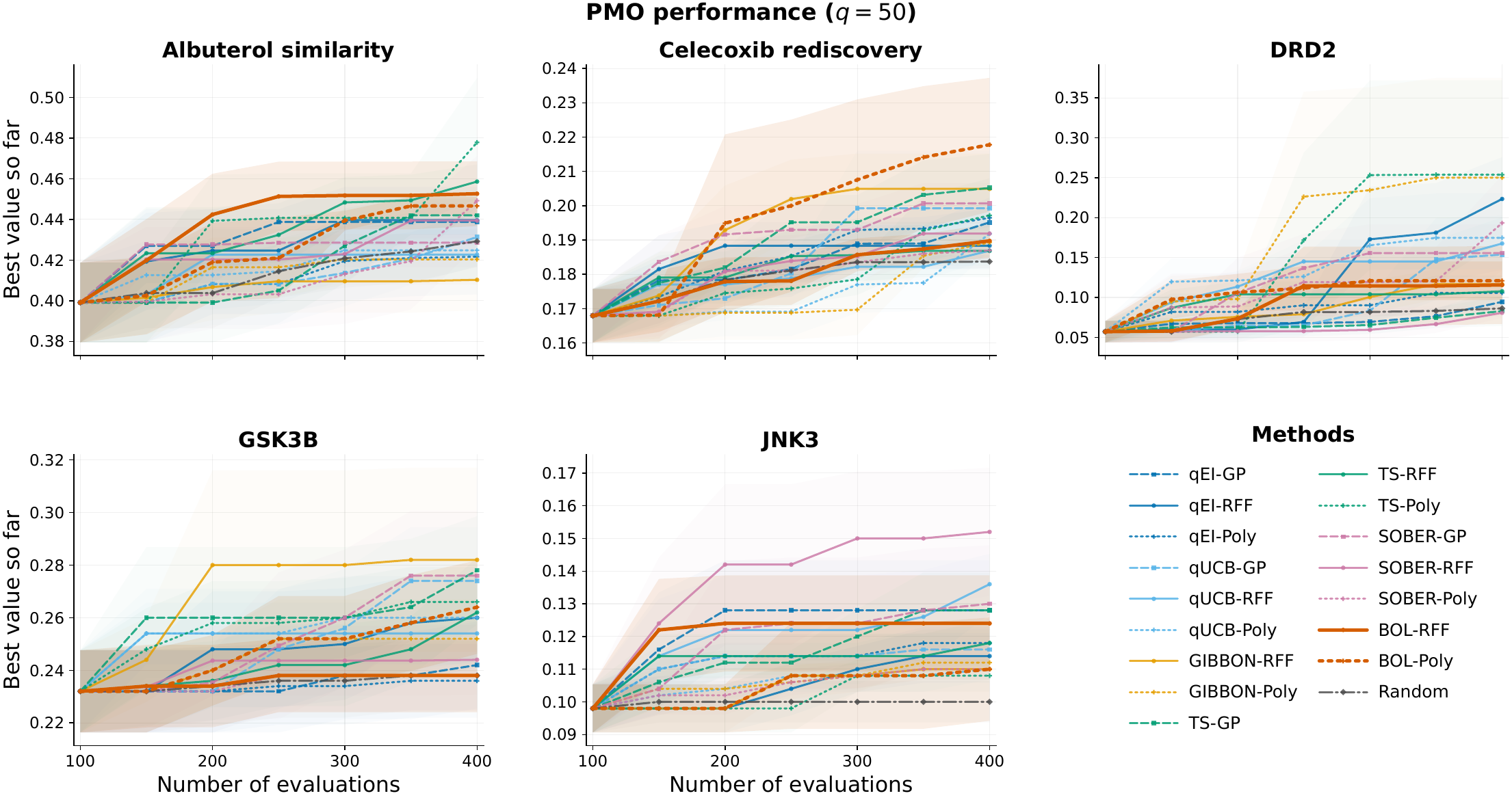}
    \caption{Mean best-so-far trajectories for $q=20$ (top) and $q=50$
    (bottom) of PMO experiment.}
    \label{fig:pmo-trajectories}
\end{figure*}


\begin{table}[t]
    \centering
    \small
    \caption{Task-wise final ranks for \our.}
    \label{tab:pmo-task-ranks}
    \begin{tabular}{lcc}
        \toprule
        Task & \our--\texttt{Poly} & \our--\texttt{RFF} \\
        \midrule
        Albuterol
        & $4.95\pm0.93$ (1)
        & $7.58\pm1.04$ (3) \\
        Celecoxib
        & $8.00\pm1.06$ (5)
        & $8.85\pm1.12$ (11) \\
        DRD2
        & $7.18\pm1.06$ (3)
        & $9.60\pm1.06$ (10) \\
        GSK3$\beta$
        & $8.45\pm1.13$ (7)
        & $9.70\pm1.02$ (12) \\
        JNK3
        & $10.33\pm1.17$ (15)
        & $8.38\pm0.93$ (6) \\
        \bottomrule
    \end{tabular}
\end{table}

\begin{table}[h]
    \centering
    \small
    \caption{Batch-size-specific final ranks for \our.}
    \label{tab:pmo-batch-ranks}
    \begin{tabular}{ccc}
        \toprule
        Batch size $q$ & \our--\texttt{Poly} & \our--\texttt{RFF} \\
        \midrule
        10  & $7.30\pm0.99$ (3)  & $9.04\pm1.01$ (10) \\
        20  & $6.84\pm1.01$ (1)  & $8.22\pm1.01$ (5)  \\
        30  & $8.82\pm1.04$ (7)  & $8.26\pm0.80$ (4)  \\
        50  & $8.16\pm0.99$ (3)  & $9.76\pm0.87$ (15) \\
        \bottomrule
    \end{tabular}
\end{table}

\begin{table*}[!t]
    \centering
    \caption{Gene-screen tasks.  All objectives are transformed so that larger
    values are preferred.  The full-pool size is reported before constructing
    the seed-specific 2,048-gene benchmark pool.}
    \label{tab:gene-tasks}
    \begin{tabular}{@{}lll r@{}}
        \toprule
        Task & Biological system & Optimization target & Pool size \\
        \midrule
        Schmidt IFN-$\gamma$ & Primary human T cells & IFN-$\gamma$ production & 17,457 \\
        Schmidt IL-2 & Primary human T cells & IL-2 production & 17,457 \\
        Zhuang NK & K562 cancer cells and NK cells & Susceptibility to NK killing & 17,518 \\
        Sanchez Tau & Neuronal tau screen & Modifiers of tau abundance & 17,168 \\
        Zhu SARS-CoV-2 & Viral-entry screen & SARS-CoV-2 host factors & 17,564 \\
        \bottomrule
    \end{tabular}
\end{table*}

\paragraph{Additional results.}
From Figure~\ref{fig:pmo-trajectories}, trajectory-based evaluation supports the same qualitative conclusions as the final-rank analysis. Over the $4$ batch sizes, \our-\texttt{Poly} achieves a mean AUC rank of $8.57$ (fourth of 18 methods), while \our-\texttt{RFF} achieves $8.82$ (eighth). This indicates that the favorable final ranking of \our--\texttt{Poly} is maintained throughout the optimization trajectory rather than arising solely from late-stage improvements.
Tables~\ref{tab:pmo-task-ranks} and~\ref{tab:pmo-batch-ranks} further break down the aggregate rankings by task and batch size. Parenthesized values denote the position among all $18$ strategies. Across the $25$ task--batch-size combinations, \our-\texttt{Poly} ranks first in four cases, among the top three in seven cases, and among the top five in eleven cases. \our-\texttt{RFF} ranks first in one case, among the top three in three cases, and among the top five in ten cases. This cell-level analysis further supports that \our's strong aggregate ranking arises from consistently competitive performance across many settings rather than a small number of isolated wins.

As expected, the proposed covariance inflation strategy transfers effectively across diverse molecular optimization tasks without task-specific tuning. All PMO experiments use the same default setting $c=1/(q-1)$. Developing more principled or task-adaptive calibration strategies remains an interesting direction for future work.


\subsection{Batch optimization for genetic screens}

We evaluate \our{} on five finite-pool genetic-intervention tasks from the GeneDisco benchmark \cite{MehrjouSJNGBS22}.  These tasks span immune-cell signalling, cancer-cell susceptibility to immune killing, neuronal protein homeostasis, and viral entry.  In particular, the two Schmidt assays measure regulators of IFN-$\gamma$ and IL-2 production in stimulated primary human T cells; the Zhuang assay searches for cancer-cell genes controlling susceptibility to natural-killer-cell cytotoxicity; the Sanchez assay identifies modifiers of neuronal tau abundance; and the Zhu assay identifies host factors that regulate SARS-CoV-2 entry. These tasks provide a heterogeneous test of whether an acquisition rule remains useful across distinct biological
phenotypes.

\paragraph{Search space.} We represent each gene by a released $200$-dimensional Gene2Vec embedding.  These features are learned from transcriptome-wide co-expression \cite{Du2018Gene2vecDR}. For every task and seed, we sample $2,048$ candidate genes uniformly without replacement.  The sampled pool is shared by all methods and batch sizes for that task--seed pair, and is recorded by its gene identifiers, original indices, deterministic selection seed, and SHA-256 hash. 

\paragraph{Objective.} The five assays are used as finite-pool, offline experimental-design benchmarks: querying a gene reveals its recorded assay value. Gene symbols are normalized to approved HGNC names before intersecting each target with the Gene2Vec feature table. Following the benchmark loader in GeneDisco, we make every problem a maximization task. Table~\ref{tab:gene-tasks} summarizes the objectives for each task. Specifically, Schmidt IFN-$\gamma$ and IL-2 represent related T-cell activation phenotypes.  Zhuang NK measures genes in cancer cells that affect their vulnerability to primary human NK-cell killing.  Sanchez Tau targets pathways that modify cellular tau levels, a phenotype relevant to neurodegeneration. Zhu SARS-CoV-2 targets host dependencies for viral entry.  This combination therefore tests transfer across immune signalling, cancer immunology, neurobiology, and infectious disease.

The primary outcome is normalized area under the top-$10\%$ recall trajectory from $100$ to $400$ evaluations.  It rewards early identification of high-value genes while retaining the same total evaluation budget for all batch sizes. Within each task--batch--seed case, methods are ranked by this AUC in descending order, with average ranks for ties.  We then average case-wise ranks; lower is better.

\paragraph{Evaluation}
For a task with objective vector $y$, let $\mathcal{T}$ be the indices of the largest $10\%$ of pool values and let $\mathcal{O}_b$ denote all genes observed by evaluation budget $b$.  Recall is $R(b)={|\mathcal{O}_b\cap\mathcal{T}|}/{|\mathcal{T}|}$. The primary score is the trapezoidal AUC of $R(b)$, normalized by the interval length between the initial and final recorded budgets.  Because every run uses
the same 100 initial and $300$ optimization evaluations, this quantity compares how quickly methods recover high-value genes without confounding total budget.

\begin{table}[t]
    \centering
    \small
    \caption{Task-wise top-$10\%$ recall AUC ranks for BOL on the
    GeneDisco benchmark.}
    \label{tab:gene-task-ranks}
    \begin{tabular}{lcc}
        \toprule
        Task & BOL--Poly & BOL--RFF \\
        \midrule
        Sanchez Tau
        & $3.82\pm0.34$ (3)
        & $3.85\pm0.34$ (4) \\

        Schmidt IFN-$\gamma$
        & $4.08\pm0.40$ (4)
        & $4.18\pm0.33$ (5) \\

        Schmidt IL-2
        & ${2.97\pm0.34}$ (1)
        & $4.42\pm0.36$ (5) \\

        Zhu SARS-CoV-2
        & $4.02\pm0.38$ (5)
        & ${3.65\pm0.39}$ (1) \\

        Zhuang NK
        & $4.47\pm0.34$ (6)
        & $3.87\pm0.37$ (3) \\
        \bottomrule
    \end{tabular}
\end{table}

\begin{table}[t]
    \centering
    \small
    \caption{Batch-size-wise top-$10\%$ recall AUC ranks for BOL on the
    GeneDisco benchmark.}
    \label{tab:gene-batch-ranks}
    \begin{tabular}{ccc}
        \toprule
        Batch size $q$ & BOL--Poly & BOL--RFF \\
        \midrule
        20
        & $4.02\pm0.29$ (5)
        & $3.94\pm0.28$ (4) \\

        30
        & ${3.80\pm0.30}$ (2)
        & $4.08\pm0.28$ (5) \\

        50
        & $3.79\pm0.27$ (3)
        & $3.96\pm0.28$ (4) \\
        \bottomrule
    \end{tabular}
\end{table}

\begin{table*}[t]
    \small
    \centering
    \caption{Acquisition time per round (seconds) on GeneDisco.}
    \begin{tabular}{@{}llrrrr@{}}
    \toprule
    Surrogate & Method & Fit & Acquisition & Total [IQR] & Wall \\
    \midrule
    Poly & {\our} & {0.21} & {6.96} & {7.15 [7.01, 7.47]} & {7.20} \\
    Poly & \texttt{TS} & 0.22 & 7.12 & 7.34 [7.11, 7.50] & 7.39 \\
    Poly & \texttt{SOBER} & 0.21 & 1.31 & 1.52 [1.11, 1.99] & 1.56 \\
    Poly & \texttt{GIBBON} & 0.25 & 57.48 & 57.73 [57.00, 59.36] & 57.78 \\
    Poly & \texttt{qEI} & 0.20 & 121.6 & 121.8 [108.2, 157.6] & 121.8 \\
    Poly & \texttt{qUCB} & 0.20 & 118.3 & 118.5 [106.1, 154.0] & 118.6 \\
    \midrule
    RFF & {\our} & {0.08} & {0.63} & {0.71 [0.51, 0.96]} & {0.75} \\
    RFF & \texttt{TS} & 0.28 & 0.66 & 0.94 [0.72, 1.19] & 0.98 \\
    RFF & \texttt{SOBER} & 0.24 & 30.87 & 31.11 [21.36, 42.31] & 31.15 \\
    RFF & \texttt{GIBBON} & 0.08 & 277.9 & 278.0 [264.8, 291.7] & 278.0 \\
    RFF & \texttt{qEI} & 0.23 & 1050.8 & 1051.1 [1035.9, 1107.8] & 1051.1 \\
    RFF & \texttt{qUCB} & 0.23 & 1065.8 & 1066.0 [1048.2, 1108.7] & 1066.0 \\
    \midrule
    GP & \texttt{TS} & 0.02 & 0.99 & 1.00 [0.80, 1.23] & 1.05 \\
    GP & \texttt{SOBER} & 0.02 & 5.48 & 5.50 [3.62, 6.54] & 5.57 \\
    GP & \texttt{GIBBON} & 0.02 & 72.85 & 72.87 [70.79, 73.82] & 72.94 \\
    GP & \texttt{qEI} & 0.26 & 220.2 & 220.5 [203.2, 264.5] & 220.5 \\
    GP & \texttt{qUCB} & 0.02 & 215.3 & 215.3 [203.9, 238.8] & 215.4 \\
    \bottomrule
    \end{tabular}
    \label{tab:full_time}
\end{table*}

\paragraph{Additional results.}
Table~\ref{tab:gene-task-ranks} reveals a clear interaction between the surrogate model and the biological assay. \our--\texttt{Poly} ranks first on the Schmidt IL-2 task, with mean rank $2.97\pm0.34$, compared with $3.68$ for its same-surrogate TS baseline. This is also the task on which \our--\texttt{Poly} has its strongest paired top-$k$ AUC improvement over \texttt{TS}. 
\our--\texttt{RFF} provides complementary performance. It ranks first on the Zhu SARS-CoV-2 task, with mean rank $3.65\pm0.39$, ahead of \texttt{TS}--\texttt{RFF} at $3.70$. It also ranks third on Zhuang NK and remains near the leading group on Sanchez Tau. On the latter task, \our--\texttt{Poly} and \our--\texttt{RFF} rank third and fourth, respectively. The Schmidt IFN-$\gamma$ task is less favorable to both variants, which rank fourth and fifth within comparisons. \our--\texttt{Poly} is also relatively weak on Zhuang NK, ranking sixth, while \our--\texttt{RFF} is stronger on the same assay. Conversely, \our--\texttt{RFF} ranks fifth on Schmidt IL-2, where \our--\texttt{Poly} ranks first. 

Table~\ref{tab:gene-batch-ranks} shows substantially less variation across batch sizes. The mean rank of \our--\texttt{Poly} varies only from $3.79$ to $4.02$, while \our--\texttt{RFF} varies from $3.94$ to $4.08$. This narrow range indicates that the overall competitiveness of \our{} is not driven by a single favorable experimental throughput.

These results are relevant to practical genetic screening, where batch size is usually determined by assay capacity. \our{} does not require a narrowly tuned value of $q$ to remain competitive: both surrogate variants stay close to the center of the leading group. The task-level differences are larger than the batch-size-level differences, suggesting that surrogate--phenotype compatibility is more consequential than experimental throughput in this benchmark.

The computational cost of all $18$ methods is reported in Table~\ref{tab:full_time}. Beyond the weight-space surrogates discussed in the main text, the full comparison further shows that joint optimization methods remain computationally expensive when combined with GP surrogates.

\paragraph{Additional Baseline Comparisons.}
To further assess the performance and computational
efficiency of \our{}, we conduct additional comparisons
on GeneDisco with Kriging Believer (KB) \cite{Ginsbourger2010}
and Local Penalization (LP) \cite{GonzalezDHL16},
which construct batches sequentially through hallucinated
observations and acquisition penalization, respectively,
as well as \texttt{qPO} \cite{FromerWMTHC25}, which
maximizes the probability of including the optimum
within a batch.
Among the five compared methods, \our{}-Poly achieves
the lowest mean rank (2.48), followed by \texttt{qPO}-GP
(2.84), \our{}-RFF (2.88), KB (3.36), and LP (3.44).
The average acquisition times of KB and LP are
123.05\,s and 90.38\,s, respectively, whereas
\texttt{qPO}-GP requires only 4.95\,s.
These results highlight the competitive optimization
performance of \our{} and further illustrate the
trade-off between optimization quality and computational
cost across different batch construction strategies.

\section{Limitations \& Impact}
\label{appendix_limitationimpact}

\paragraph{Limitations.}
Our work opens several directions for future research. First, we assume a simple Gaussian prior over surrogate weights and treat the candidate pool as fixed. In many scientific domains, informative priors exist over both surrogate parameters and candidate spaces \cite{LiCMPL26}. Incorporating such priors into the decision distribution may further improve sample efficiency and experimental relevance.

Second, although the proposed decision layer is independent of the underlying surrogate, its effectiveness ultimately depends on the quality of the learned representation and predictive model. Our experiments reveal that different surrogate representations are preferable for different tasks, suggesting that representation learning, surrogate selection, and decision making should be studied jointly. In particular, principled estimation of surrogate misspecification could provide a more adaptive way to determine the amount of covariance inflation, rather than relying on a fixed schedule.

Finally, our current sampling strategy deliberately favors simplicity by drawing weight hypotheses directly from the inflated decision distribution. While computationally efficient, it does not explicitly coordinate the sampled hypotheses to maximize joint coverage or diversity. Developing structured sampling strategies that preserve the computational advantages of decomposable decisions while improving explainable diversity remains an important direction for future work.

\paragraph{Broader impact.}
Our framework provides a computationally efficient approach for candidate recommendation in high-throughput experimental design, with the potential to reduce both the time and cost required for scientific discovery in domains such as drug discovery and functional genomics. More broadly, our work advocates a weight-space perspective that separates representation learning from Bayesian decision making. As foundation models continue to produce increasingly expressive representations, we believe such a modular interface offers a scalable framework for connecting learned representations with principled experimental decisions. We hope this perspective motivates future research toward more efficient and interpretable AI-driven scientific discovery, ultimately enabling more capable lab automation.


\end{document}